\documentclass[10pt,twocolumn,letterpaper]{article}

\usepackage[pagenumbers]{cvpr} %

\usepackage{stmaryrd}
\usepackage{trimclip}
\usepackage{multirow}
\usepackage{listings}

\newif\ifdraft
\draftfalse

\ifdraft

\newcommand{\dale}[1]{{\color{blue}[\textbf{Dale:} #1]}}

\newcommand{\paul}[1]{{\color{orange}[\textbf{Paul:} #1]}}

\else

\newcommand{\dale}[1]{}
\newcommand{\paul}[1]{}

\fi

\makeatletter
\DeclareRobustCommand{\shortto}{%
  \mathrel{\mathpalette\short@to\relax}%
}

\newcommand{\short@to}[2]{%
  \mkern2mu
  \clipbox{{.5\width} 0 0 0}{$\m@th#1\vphantom{+}{\shortrightarrow}$}%
  }
\makeatother

\newcommand{\ourmethod}{AlignDeformer\xspace}
\newcommand{\deformfield}{deformation field\xspace} %
\newcommand{\displacefield}{3D displacement field\xspace}
\newcommand{\deform}[2]{#1 \shortto #2}

\newif\ifdraft
\draftfalse %

\usepackage{amssymb}
\usepackage{comment}
\usepackage{pifont}
\usepackage{overpic}
\usepackage{soul}
\usepackage{microtype}
\usepackage{mathtools}

\DeclareMathOperator*{\argmin}{arg\,min}
\newcommand{\greencheck}{\textcolor{green!70!black}{\ding{51}}}
\newcommand{\redx}{\textcolor{red}{\ding{55}}}

\definecolor{cvprblue}{rgb}{0.21,0.49,0.74}
\usepackage[pagebackref,breaklinks,colorlinks,allcolors=cvprblue]{hyperref}

\def\confName{CVPR}
\def\confYear{2027}

\title{\ourmethod: Learning Aligned Deformation Spaces for 3D Shapes}

\author{Dale Decatur$^{1,2}$
\hspace{10mm}
Honglin Chen$^3$
\hspace{10mm}
Karran Pandey$^4$
\hspace{10mm}
Anna Frühstück$^2$\\
Rana Hanocka$^1$
\hspace{10mm}
Niloy J. Mitra$^{5,2}$
\hspace{10mm}
Paul Guerrero$^2$
\\ \\
$^1$University of Chicago
\hspace{10mm}
$^2$Adobe Research
\hspace{10mm}
$^3$Columbia University\\
$^4$University of Toronto
\hspace{10mm}
$^5$University College London
}

\begin{document}
\twocolumn[{%
\renewcommand\twocolumn[1][]{#1}%
\maketitle
\begin{center}
    \centering
    \includegraphics[width=\textwidth]{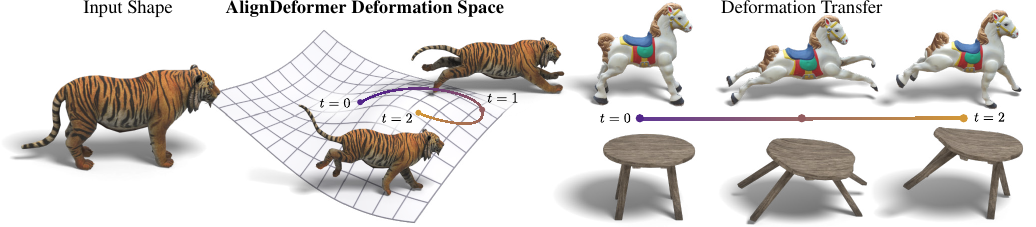}
    \captionof{figure}{\ourmethod{} learns latent deformation spaces that align across shapes and can be used to explore deformations. Given a 3D shape, we can explore its deformations (middle) and transfer them to new shapes, even for shapes from a different category (right).
    }
    \label{fig:teaser}
\end{center}

}]
\begin{abstract}
Current 3D generators simplify the creation of high-quality assets, but deforming them remains difficult: a deformation found on one shape cannot be directly reused on another.
We introduce \ourmethod{}, a feed-forward model that learns aligned deformation spaces: per-shape spaces of plausible deformations whose coordinates are shared; one deformation code produces analogous deformations on new shapes both within and across categories.
Our key insight is to encode the deformation, not the deformed shape: codes are relative to a base shape, and a decoder, conditioned on a target shape, maps them to target deformation fields.
Semantic alignment emerges on its own, even though every training pair shows two poses of the same shape and we use no correspondences, rigs/skeletons, or semantic labels.
The resultant spaces are dense, codes transfer between shapes, and can be scaled or composed near the origin, enabling fast motion transfer, variation exploration, text-driven sliders, and drag-based editing.
\ourmethod{} is the only evaluated representation that is aligned: its alignment within a category is preferred by humans and VLMs roughly two to three times as often as baselines and cross-category roughly 10 times as often. It also improves deformation space interpretability while maintaining reconstruction accuracy.

\end{abstract}
    
\section{Introduction}
\label{sec:intro}

\begin{figure*}[t]
    \centering
    \newcommand{\pl}{-2}
    \newcommand{\plt}{7}
    \begin{overpic}[width=\textwidth]{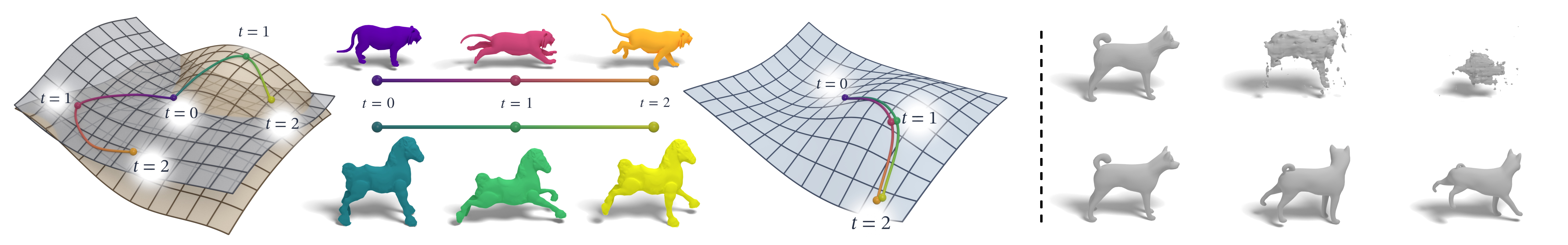}
    \put(0,  \pl){\textcolor{black}{Non-Aligned Latent Space}}
    \put(42, \pl){\textcolor{black}{Aligned Latent Space (Ours)}}
    \put(78,  \plt){\textcolor{black}{Sparse Space}}
    \put(75,  \pl){\textcolor{black}{\textbf{Dense Space (Ours)}}}
    \end{overpic}
    \vspace{-2mm}
    \caption{\ourmethod{} learns dense latent deformation spaces that align across shapes. \textbf{Left}: for traditional non-aligned latent spaces, semantically similar deformation sequences are encoded with different latent trajectories for different shapes. In contrast, our latent space gives similar trajectories for similar deformation sequences across shapes. \textbf{Right}: global shape spaces are sparse in the sense that random walks in latent space around a given shape quickly devolve into noise. Our latent space is dense: random walks around a shape expose plausible deformations.}
    \label{fig:demo}
\end{figure*}
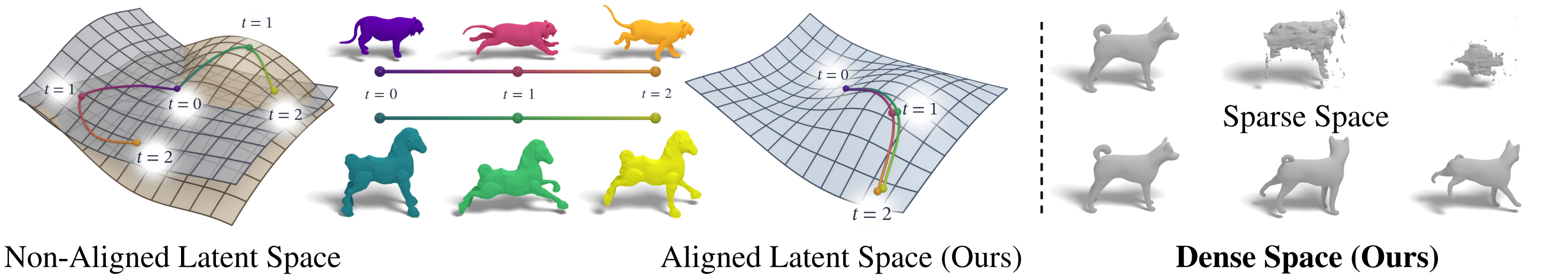

Creators can use 3D generators to produce high-quality static assets~\cite{xiang2025structured,li2025triposg,zhang2023dshape2vecset}, but bringing an asset to life (e.g., posing an animal, animating a character, articulating a cabinet) still means building deformation controls asset by asset. Current methods do not unlock easy exploration options. Controls that lower a tiger's head do not yet carry over to a horse, let alone to a desk lamp.
We seek \emph{aligned deformation spaces}: for every shape, a compact space of its plausible deformations whose coordinates are shared across shapes (both within and across  categories), so that one deformation code yields an analogous deformation on any shape (\cref{fig:teaser}).
We learn such spaces in an unsupervised manner without ever putting shapes into correspondence.

Existing approaches either rely on correspondence or lack such an alignment across categories.
Deformation transfer~\cite{sumner2004deformation} and retargeting~\cite{gleicher1998retargetting} require matched vertices, keypoints, or rigs/skeletons, which are tedious within categories and ill-defined across them. Yet, semantically, a tiger and a desk lamp can both nod.
Learned transfer relaxes this requirement but remains largely domain-specific. Pose and motion transfer methods focus on characters~\cite{liao2022skeleton,wang2023zero,muralikrishnan2024temporal,muralikrishnan2025smf}, while \mbox{DeformSyncNet's} synchronized deformation spaces are limited to a single category of human-made shapes~\cite{sung2020deformsyncnet}.
In contrast, latent spaces avoid correspondence, but lack alignment. For 3D generators~\cite{li2025triposg,xiang2025structured}, most latent offsets decode to noise, and few transfer between shapes. Local shape spaces~\cite{chen2026vips,geng2026neurok} are dense but encode entire deformed shapes, causing the same code to represent different deformations across shapes (\cref{fig:demo}).

Our key insight is to encode the deformation, not the deformed shape.
We represent each deformation relative to its base shape, so that the origin is the identity (no deformation) for every shape, and decode it into a deformation field conditioned on the base shape.
Because the decoder is conditioned on the base shape, the code only has to describe how the shape changes. Recurring deformations, such as lowering a head or opening a drawer, therefore tend to receive the same coordinates on every shape, even across categories.
We find that semantic alignment \textit{emerges} without any cross-shape supervision. Every training pair shows two poses of the same shape, and our method uses no correspondences, rigs/skeletons, or semantic labels.

We realize this idea in \ourmethod{}, an amortized encoder--decoder built on top of pretrained 3D shape features~\cite{li2025triposg,zhou2026meshfm} and trained on animal, character, and articulated-object motions.
Given an unseen shape, it builds the shape's deformation space in a single forward pass, and every code decodes to a deformation field that moves the input mesh directly, preserving its identity.
During inference, we transfer a deformation by encoding it on one shape and decoding it on another, as shown in Fig.~\ref{fig:teaser}.

\begin{figure}[b!]
    \centering
    \includegraphics[width=\linewidth]{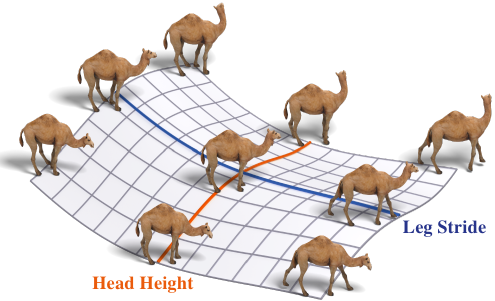}
    \caption{\textbf{Latent Space Arithmetic.} \ourmethod encodes salient semantic deformations into largely straight directions in our latent space. As a result, we can perform latent space arithmetic to scale a given semantic property (such as head height), composite different properties together (\ie simultaneously raising the head and opening the stride) or even subtract a semantic component (such as lowering the head, while leaving leg stride untouched).}
    \label{fig:composition}
\end{figure}

We evaluate alignment both within and across categories in a study with human participants and a VLM.
Compared to baselines like NeuROK~\cite{geng2026neurok}, ViPS~\cite{chen2026vips}, and TripoSG~\cite{li2025triposg}, our alignment within a shape category is preferred by humans and VLMs roughly two to three times as often; for shapes across categories roughly 10 times as often. 
Additionally, we show that our spaces match specialist models in accuracy while being more interpretable. Deformations are more dense, smooth, and compositional in our space than baselines, so codes can be scaled and added (\cref{fig:composition}).
Together, these properties enable interactive motion transfer, variation exploration, text-driven sliders, and drag-based editing.
In summary, our contributions are:
\begin{itemize}
    \item a relative, shape-conditioned deformation parameterization under which semantic alignment and interpretability emerge without correspondences, labels, or cross-shape training pairs;
    \item \ourmethod{}, a feed-forward encoder and decoder architecture that can map to/from this parameterization
    for unseen animals/characters and articulated objects; and
    \item an evaluation of alignment within and across categories and edit space interpretability, in which \ourmethod{} is the only evaluated representation that is both aligned and interpretable.
\end{itemize}

\section{Related Work}
\label{sec:related-work}

Prior work relates deformations across shapes through shared control structures, correspondence, or language; latent shape spaces require none of these, but do not align.

\smallskip
\noindent\textbf{Deformation controls.}\quad
Classical methods deform a single shape through explicit controls: points or regions~\cite{sorkine2004laplacian,sorkine2007rigid,sumner2007embedded}, cages~\cite{ju2023mean,stroter2024survey}, or curves~\cite{gal2009iwires}.
Learned variants add data-driven priors or semantically aware weights~\cite{yifan2020neural,tang2022neural,liu2026deep}, but placing handles remains tedious~\cite{kho2005sketching}; importantly,  the controls of one shape do not transfer to another.
Controls align across shapes only when their structure is shared.
Shapes rigged with the same skeleton~\cite{lewis2000pose,jacobson2011bounded} can exchange motion through retargeting~\cite{gleicher1998retargetting}; automatic rigging~\cite{liu2025riganything} lowers the cost of a rig, and AnyTop~\cite{gat2025anytop} relates the joints of different skeletons through text descriptions.
Parametric models such as SMPL~\cite{SMPL:2015} and SMAL~\cite{zuffi20173d} share one template, so their pose parameters are aligned by construction, and shape and pose can even be disentangled without supervision~\cite{zhou2020unsupervised}, but only for meshes registered to a common template.
Our deformation spaces require no handles, rigs, or templates.

\smallskip
\noindent\textbf{Deformation transfer.}\quad
Transfer methods match shapes, explicitly or implicitly, to carry deformations between them.
Deformation transfer~\cite{sumner2004deformation} copies per-triangle deformations through a dense correspondence derived from user-placed markers.
Learned pose and motion transfer removes the need for rigs and templates~\cite{liao2022skeleton,wang2023zero,muralikrishnan2024temporal,muralikrishnan2025smf}, but is trained on humanoid or animal characters and moves a given pose or motion onto a target.
Within one category of human-made shapes, \mbox{DeformSyncNet}~\cite{sung2020deformsyncnet} synchronizes per-shape deformation spaces, \mbox{DeepMetaHandles}~\cite{liu2021deepmetahandles} learns meta-handles that act consistently across shapes, and \mbox{ShapeFlow}~\cite{jiang2020shapeflow} learns deformation flows between shapes; all three relate shapes geometrically.
\ourmethod{} transfers deformations across categories, where correspondences are undefined, and semantic alignment emerges.

\smallskip
\noindent\textbf{Text-driven animation and editing.}\quad
Text remains a category-agnostic interface.
Text-to-motion models animate characters~\cite{wang2026bimotion}, rigged assets with diverse skeletons~\cite{mou2026unimate}, or arbitrary meshes~\cite{wu2025animateanymesh}; \mbox{AnimateAnyMesh}, like us, encodes motion relative to the initial shape, but to generate animations from prompts rather than to expose an aligned space.
Text-driven editing~\cite{lu2024advances} either distills 2D diffusion priors~\cite{dinh2025geometryinstyle,dinh2026radmesh,sella2023vox}, which requires slow test-time optimization, or reconstructs edited multiview renderings~\cite{barda2025instant3dit}, which can drift from the input's identity.
A prompt, however, specifies intent rather than a particular deformation: it cannot reproduce an observed deformation or set its intensity, and generated samples do not form a space that can be navigated.
Instead, our text-driven sliders use language only to locate an endpoint inside an aligned deformation space.

\smallskip
\noindent\textbf{Latent shape spaces.}\quad
The global latent spaces of 3D generators~\cite{li2025triposg,hunyuan3d2025hunyuan3d,xiang2025structured,jun2023shap} support edits
using latent trajectories or text instructions~\cite{lim2026tango,zhou2026anchorflow,nie2026editflow3d,wang2026semanticslider3d,chen2024shap,parelli2025latte}, but to cover all shapes they are high-dimensional and sparsely populated: random offsets decode to noise (\cref{fig:demo}, right), and an edit direction found for one shape does not carry over to another.
Local shape spaces model only the neighborhood of a base shape, which keeps them dense: ViPS~\cite{chen2026vips} covers the poses of rigged animals and characters, and \mbox{NeuROK}~\cite{geng2026neurok} the states of articulated objects.
Their coordinates, however, encode complete deformed shapes, so the neighborhoods of different shapes are organized differently (\cref{fig:demo}, left).
\ourmethod{} keeps this density, but encodes deformations relative to the base shape, which aligns them.

\section{Method}
\label{sec:method}

\begin{figure}[t!]
    \centering
    \includegraphics[width=\columnwidth]{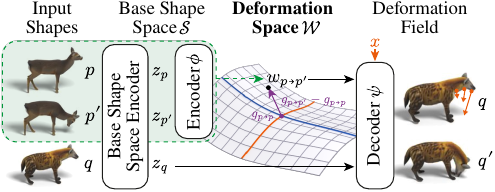}
    \caption{\textbf{Overview}. Given a shape $q$, we can explore deformations $q'$ by exploring our deformation space $\mathcal{W}$. A point $w \in \mathcal{W}$ corresponds to a deformation and can be applied to $q$ using our decoder $\psi$, which models a deformation field that can be conditioned on $q$. $w$ can either be found by exploration or by encoding an existing deformation, for example from $p$ to $p'$.}
    \label{fig:overview}
\end{figure}

We represent the distribution of plausible deformations $p'$ of a shape $p$ in a low-dimensional \emph{deformation space} $\mathcal{W}$, where the origin corresponds to $p$ itself (i.e., it approximates the identity deformation), plausible deformations $p'$ are regularized towards a normal distribution centered at the origin, 
and
the same coordinate $w \in \mathcal{W}$ represents semantically similar deformations when applied to two different shapes $p$ and $q$.
To construct this space, we represent shapes $p$ as latent vectors $z_p$ in a pretrained base shape space $\mathcal{S}$,
train a conditional encoder $\phi(z_{p'}\ |\ z_p)$ that maps a shape deformation $\deform{p}{p'}$ to a point $w \in \mathcal{W}$, and a conditional decoder $\psi(x, w\ |\ z_p)$ that models the deformation $w$ as a \deformfield that can be queried at any point $x \in \mathbb{R}^3$ and can directly deform the shape $p$. See Figure~\ref{fig:overview} for an overview.

\subsection{Base Shape Space}
To generalize across diverse 3D shapes, %
we build on top of a pre-trained base shape space $\mathcal{S}$. We concatenate two types of pre-trained latent features for our base shape space: (i)~TripoSG~\cite{li2025triposg} as a generative latent that fully describes every detail of a shape in a fixed-size latent vector
and (ii)~MeshFM~\cite{zhou2026meshfm} as an analytic latent that provides a coarse semantic description and helps identify mesh parts. TripoSG is defined as a fixed-length set of $2048$ latent tokens of dimension $64$ each; we denote their concatenation $z_p^\text{T}$. MeshFM uses a Triplane~\cite{chan2022triplane} representation defined by three feature planes; we denote their concatenation $z_p^\text{M}$.
The triplane can be queried at any 3D point $x$ to get MeshFM features at that point. As the resulting features are high-dimensional, we precompute a PCA projection down to the same number of dimensions as the TripoSG tokens ($64$; see supplement for details). We denote querying the triplane followed by PCA as $\text{Tri}(x|z_p^\text{M})$.
Concatenating the two representations gives a feature vector $z_p \coloneqq [z_p^\text{T}, z_p^\text{M}] \in \mathcal{S}$.

\subsection{Deformation Space Encoder}
\label{subsec:deformation-space}

Our encoder $\phi(z_{p'}\ |\ z_p)$ maps the shape latents $z_{p'}, z_{p}$ of
a plausible deformation $\deform{p}{p'}$
to our deformation space $\mathcal{W}$.

To process a shape space latent $z_p$,
recall that its component $z_p^\text{T}$ is a token set, while $z_p^\text{M}$ represents a triplane. We transform $z_p^\text{M}$ into a token set as well so that we can process the two representations as a single token set. We do this by sampling $2048$ 3D points using farthest point sampling on the surface of $p$, query the triplane at each 3D point and project the resulting feature vectors to the same number of dimensions ($64$) as the TripoSG tokens. This gives us a combined token set $\{z_{p,i}\}$:
\begin{align}
    \{z_{p,i}\} \coloneqq & \{z^\text{T}_{p,j} + c_\text{T}\}\ \cup\ \nonumber \\
    & \{\xi\left([\text{PE}(x_k), \text{Tri}(x_k|z^\text{M}_p)]\right) + c_\text{M}\}_{x_k \in \text{FPS}(p)},
\end{align}
where $\text{FPS}(p)$ denotes farthest point sampling of the shape $p$, $\text{Tri}(x | z)$ is the triplane query with PCA as described in the previous section, $\text{PE}(x)$ is a sinusoidal positional encoding of $x$, and $\xi$ denotes a learned linear projection to $64$ dimensions; $c_\text{T}$ and $c_\text{M}$ are learned constants that distinguish TripoSG tokens from MeshFM tokens.

We then encode the token representation $\{z_{p',i}\}$ of the deformed shape into a low-dimensional local shape space that is conditioned on the representation $\{z_{p,i}\}$ of the undeformed shape using the encoder $\chi$:
\begin{align}
    g_{\deform{p}{p'}} \coloneqq \chi(\{z_{p',i}\}\ |\ \{z_{p,i}\}),
    \label{eq:coord}
\end{align}
with $g_{\deform{p}{p'}} \in \mathbb{R}^n$ and $n = 64 \ll 2048 \times 2 \times 64$, i.e., much smaller than the combined token dimension. The function $\chi$ is implemented as a Perceiver-style transformer~\cite{jaegle2021perceiver} without any positional encoding, so that it is invariant to the order of tokens in a shape representation.

We could use
$g_{\deform{p}{p'}}$ directly as a deformation representation; however, we find that it
does not align across shapes since it
may still carry information about the undeformed shape $p$.
To encourage the representation
to carry only information about the relative deformation, we subtract the encoding of the undeformed shape:%
\begin{align}
    w_{\deform{p}{p'}} \coloneqq \phi(z_{p'}\ |\ z_p) \coloneqq g_{\deform{p}{p'}} - g_{\deform{p}{p}},
    \label{eq:tangent}
\end{align}
with $w_{\deform{p}{p'}} \in \mathcal{W}$.
This also ensures that the identity deformation $w_{\deform{p}{p}}$ always maps to the deformation space origin.

\subsection{Deformation Space Decoder}
Our decoder $\psi(x, w\ |\ z_p)$
maps a deformation vector $w$ and a shape latent $z_p$ to a \deformfield that can be queried at any point $x$ and can be used to directly deform $p$.

Unlike the encoder, the decoder requires information from $z_p$ that is relevant to one specific 3D point $x$ rather than the full shape. The MeshFM component $z^\text{M}$ already allows sampling features at any point $x$ by querying the triplane. For the TripoSG component $z^\text{T}$, we use a small transformer with cross-attention from $x$ to the TripoSG tokens. The features $z_{p,x}$ that are relevant at $x$ are thus defined as:
\begin{equation}
    z_{p,x} \coloneqq \left[\nu(x | \{z^\text{T}_{p,j}\}), \text{Tri}(x|z^\text{M}_p)\right],
\end{equation}
where $\nu$ denotes the small transformer with cross-attention from $x$ to $\{z^\text{T}_{p,j}\}$ that we train together with the decoder (see the supplement for details).
The decoder then models the \deformfield as a simple MLP:
\begin{equation}
    \psi(x, w\ |\ z_p) \coloneqq \text{MLP}\left(\left[\text{PE}(x), w, z_{p,x}\right]\right), 
\end{equation}
where $\text{PE}(x)$ is a sinusoidal positional encoding of $x$.

We experiment with two types of deformation fields: (i)~a \emph{Neural Jacobian Field} (NJF)~\cite{aigerman2022neural} that is suitable for smooth non-rigid deformations that change continuously over a shape's surface, since its higher-order Jacobian representation naturally regularizes the deformation to reduce noise; and 
(ii)~a \emph{\displacefield}, which is suitable for articulated shapes, where each point is a 3D displacement vector from original to deformed position.
We can sample either to obtain per-vertex displacements $D_{\deform{p}{p'}}(v)$ for a given mesh with vertices $v \in V$, see the supplement for details.

\subsection{Training}
We train our encoder $\phi$ and decoder $\psi$ jointly on pairs of plausibly deformed shapes $(p, p'_\text{gt})$ that give us ground truth deformations $D^\text{gt}_{\deform{p}{p'}}$.
Our loss consists of both reconstruction and regularization objectives.

The reconstruction objective supervises the per-vertex displacements $D_{\deform{p}{p'}}(v)$ predicted by our decoder:
\begin{align}
\mathcal{L}_D
\coloneqq
\frac{
  \sum_{v \in V}
  \|D_{\deform{p}{p'}}(v) - D_{\deform{p}{p'}}^{gt}(v)\|_2^2
}{
  \sum_{v \in V}
  \|D_{\deform{p}{p'}}^{gt}(v)\|_2^2 + \epsilon_D
},
\end{align}
where
$\epsilon_D$ prevents division by zero.

Both the TripoSG and MeshFM features used in the encoder are computed over a set of random surface samples of a shape p. To encourage invariance to the exact choice of samples, we add a regularization term that penalizes differences in our low-dimensional shape features $g_{\deform{p}{p'}}$ for different sets of random surface samples:
\begin{equation}
\mathcal{L}_{\mathrm{cons}}
:=
\frac{1}{n}
\left\|g^{a}_{\deform{p}{p'}}-g^{b}_{\deform{p}{p'}}\right\|_2^2
+
\frac{1}{n}
\left\|g^{a}_{\deform{p}{p}}-g^{b}_{\deform{p}{p}}\right\|_2^2,
\end{equation}
where $g^a_{\deform{p}{p'}}$ and $g^b_{\deform{p}{p'}}$ denote features obtained with two different sets of random surface samples and $n$ is the feature dimension.

To obtain a compact space of plausible deformations that is easy to sample from, we regularize toward a standard normal prior, as in a VAE. We let $\chi$ predict a mean and variance instead of only a mean and use a standard KL divergence regularization on our learned deformation space:
\begin{align}
    \mathcal{L}_{\text{KL}} := -\tfrac{1}{2}\sum_{d=1}^{|w|} \Big(1 + \log\sigma^{2}_d - \mu_d^{2} - \sigma^{2}_d\Big),
\end{align}
where $\mu = w_{\deform{p}{p'}}$ and $\sigma^2 = \sigma^2_{\deform{p}{p'}} + \sigma^2_{\deform{p}{p}}$,
with $\sigma^2_{\deform{p}{p'}}$ and $\sigma^2_{\deform{p}{p}}$ being the variances predicted by $\chi$ for the current deformation and the identity deformation. At training time, we sample from this predicted distribution; at inference time, we take the mean.

Our total loss uses a weighted combination of these reconstruction and regularization components:
\begin{align}
    \mathcal{L}_{\text{total}} := \lambda_D \mathcal{L}_{D} + \lambda_\text{cons} \mathcal{L}_\text{cons} + \lambda_{\text{KL}} \mathcal{L}_{\text{KL}}.
\end{align}

\subsection{Deformation Transfer}
During training, we use the same shape $p$ for both encoder and decoder.
At inference time,
we can use different shapes $p$ and $q$ in encoder and decoder
to transfer a deformation $p'$ of $p$ to a semantically similar deformation $q'$ of $q$:
\begin{align}
D_{\deform{q}{q'}}(x) \approx \psi\left(x, \phi(z_{p'}\ |\ z_p)\ |\ z_q\right).
\label{eq:transfer}
\end{align}

\section{Experiments}
\label{sec:experiments}

We experiment with \ourmethod{} as a representation for
exploring 3D shape deformations.
We evaluate three properties that we consider essential for this task: a deformation space should be semantically \emph{aligned} across shapes, it should be \emph{accurate} so that given deformations have low reconstruction error, and it should be \emph{interpretable} in the sense that deformations can be combined with latent space arithmetic and that a traversal encounters only smoothly changing plausible deformations. We define metrics for each of these in the following sections. Table~\ref{tab:properties} compares the presence of these properties for several baselines.
Sections~\ref{subsec:alignment}, \ref{subsec:interpretability}, and \ref{subsec:recon} each focus on evaluating one of the three properties in comparison to baselines. In \cref{subsec:ablations}, we motivate several key design choices with an ablation. Additional baselines are presented in the supplement, as well as applications of our method including shape exploration through a deformation space traversal, text-guided subspace exploration and drag-based editing, all with interactive performance.

\smallskip
\noindent
\textbf{Baselines.} We compare our method to a representative set of the most similar, capable, and practical existing baselines for interactive exploration of 3D shape deformations,
TripoSG~\cite{li2025triposg}, ViPS~\cite{chen2026vips} and NeuROK~\cite{geng2026neurok}.
TripoSG is a well-known 3D generator that we use as part of our base shape space, ViPS and NeuROK each define a deformation space for 3D shapes, where ViPS focuses on characters and NeuROK on human-made articulated objects.
We use the pre-trained versions of these baselines.
Optimization-based methods such as RADmesh~\cite{dinh2026radmesh} are rather slow and cannot be used interactively.
The supplement provides additional baseline comparisons, and our ablations additionally compare to several variants of our method.

\smallskip
\noindent
\textbf{Datasets.} We evaluate on three datasets of animated 3D shapes. (i)~The ViPS~\cite{chen2026vips} dataset includes $3170$ training and $334$ test animations of different characters including humans, animals, and fantasy creatures.
(ii)~The PartNetMobility~\cite{xiang2020sapien} dataset includes $3050$ training and $372$ test animations of human-made articulated objects in different poses.
We additionally use a subset of (iii)~animated Objaverse~\cite{deitke2023objaverse} objects that includes $51$ test animations of
characters
in different poses. This is a neutral test set that our method was not
trained on.
We sample random pairs of frames from these sequences to obtain pairs of base and deformed shapes $(p,p')$.
See the supplement for dataset construction details.
For the test set used in our experiments, we select a subset of $20$ tuples $(p,p',q)$ from each test set (denoted \texttt{ViPS}, \texttt{PartNM}, and \texttt{ObjA}) that do not have artifacts and where the rest shapes $p$ and $q$ are reasonably well aligned, so that it is clear to a viewer what $q'$ should look like given $p$, $p'$ and $q$. We use a VLM for this selection to avoid bias, and only filter out cases manually where that VLM missed artifacts or severe misalignment. This gives us a total of $60$ tuples. We also select $20$ tuples using the same strategy for cross-category transfer (denoted \texttt{Cross}) where $p$ and $q$ may come from different datasets. We use \texttt{Cross} only for evaluating deformation transfer.

We train two \ourmethod{} models, one on ViPS data and one on PartNet data. In the following, we use the ViPS-trained model for test set tuples with organic base shapes and the PartNet-trained model for tuples with human-made base shapes. We use the ViPS-trained model for transfers that bridge organic and human-made shapes in either direction.

\begin{table}
\centering
\caption{\textbf{Edit Space Properties}. We compare the presence of desirable properties for shape exploration in several baselines.}
\small
\label{tab:properties}
\begin{tabular}{lccc}
\toprule
Method & Aligned & Interpretable & Accurate \\
\midrule
TripoSG~\cite{li2025triposg} & \redx & \redx & \greencheck \\
ViPS~\cite{chen2026vips} & \redx & \redx & \greencheck \\
NeuROK~\cite{geng2026neurok} & \redx & \greencheck & \greencheck \\
\textbf{\ourmethod{} (ours)} & \greencheck & \greencheck & \greencheck \\
\bottomrule
\end{tabular}
\end{table}

\begin{figure*}[t]
    \centering
    \newcommand{\pl}{-2}
    \includegraphics[width=\linewidth]{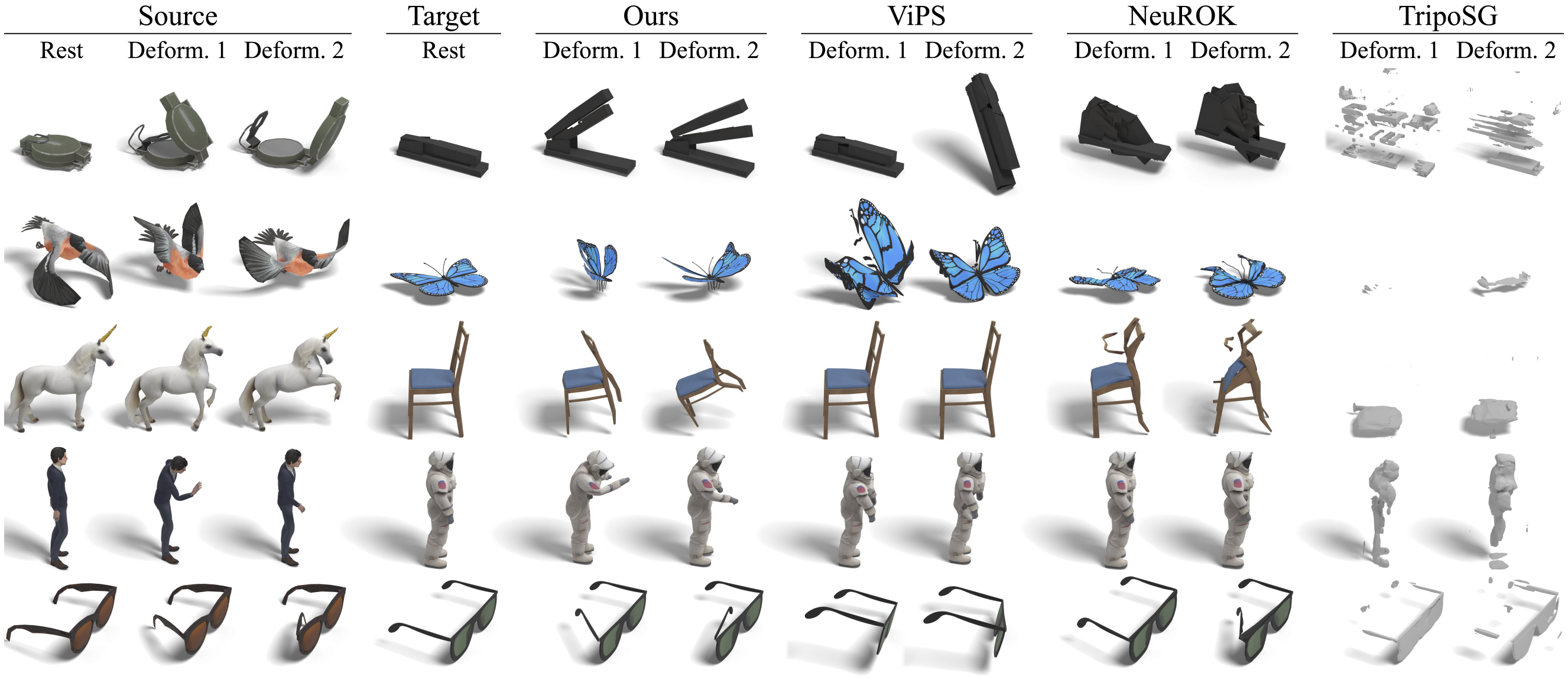}
    \vspace{-4mm}
    \caption{\textbf{Qualitative Alignment Comparison.} We compare our method to TripoSG~\cite{li2025triposg}, ViPS~\cite{chen2026vips}, and NeuROK~\cite{geng2026neurok} on the task of deformation transfer. Our method better preserves the semantics of source deformations across different target shapes, producing more plausible and consistent transfers even across highly dissimilar categories where existing methods struggle.}
    \label{fig:align-comp}
\end{figure*}

\begin{figure}
    \centering
    \includegraphics[width=\linewidth]{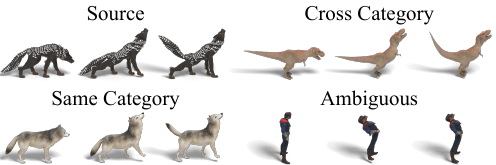}
    \caption{\textbf{Robust Deformation Transfer.} We transfer a source deformation to $3$ increasingly cross-category targets using our method. A transfer from the source wolf to another wolf (Same Category)
    produces nearly identical deformations. For a shape with different limbs (Cross Category), the pose cannot be copied exactly, yet our method still preserves key deformation features: raising the head and tail. When the transfer is ambiguous (\eg to a human), our method transfers the plausible components (throwing back the head) without deforming other parts implausibly.
    }
    \label{fig:robust-transfer}
\end{figure}

\subsection{Alignment}
\label{subsec:alignment}

We show that our semantic alignment allows trivially transferring deformations $\deform{p}{p'}$ from a shape $p$ to a shape $q$ as described in \cref{eq:transfer}.
\cref{fig:teaser,fig:robust-transfer} show a few results of our approach and \cref{fig:align-comp} compares to baselines.
We find that between structurally and semantically similar shapes (\eg the tiger $\rightarrow$ toy horse in \cref{fig:teaser}) our transferred deformations exhibit high geometric similarity. For more dissimilar shapes (\eg the compass $\rightarrow$ stapler in \cref{fig:align-comp}), the transferred deformations are geometrically quite different, yet still share key semantic characteristics (such as opening through rotation about a hinge). This indicates that our latent space represents deformations at a more abstract level than raw geometric motion.
Rig-based methods such as ViPS require joint correspondence as input which is a fundamentally ambiguous problem for heterogeneous skeletons. We use the best-effort approach of nearest neighbors in the Diff3F~\cite{Dutt_2024_CVPR} feature space that ViPS uses to annotate skeleton joints. However, the ambiguous nature of joint correspondence leads to implausible transfers (\eg bird $\rightarrow$ butterfly in \cref{fig:align-comp}).
Local latent shape-space methods such as NeuROK do not require explicit correspondence but exhibit only moderate geometric alignment and no semantic alignment. Thus NeuROK does not generalize as well to classes that exhibit sufficiently different geometry (\eg compass $\rightarrow$ stapler).
Global shape space methods, on the other hand, like TripoSG do not exhibit alignment and produce arbitrary deformations when transferring latent trajectories across shapes.

\begin{table}[t]
\centering
\setlength{\tabcolsep}{3pt}
\caption{\textbf{Deformation Space Alignment.} We compare our deformation transfer \emph{quality} and \emph{plausibility} to baselines using the Luce Spectral Ranking (LSR) score for human and VLM responses to $80$ user study forced-choice comparisons split over $4$ data categories. Our method achieves the highest human and VLM preference rates, demonstrating superior semantic alignment across shapes.}
\small
\label{tab:alignment}

\begin{tabular}{@{}c l ccccc c@{}}
\toprule
& & \multicolumn{5}{c}{Transfer Quality $\uparrow$}
  & Plaus. $\uparrow$ \\
\cmidrule(lr){3-7} \cmidrule(lr){8-8}
& Method & \texttt{ViPS} & \texttt{PartNM} & \texttt{ObjA}
  & \texttt{Cross} & All & All \\
\midrule
\multirow{3}{*}{\rotatebox[origin=c]{90}{\textit{Human}}}
& ViPS & 0.071 & 0.133 & 0.054 & 0.000 & 0.069 & 0.095 \\
& NeuROK & 0.000 & 0.202 & 0.195 & 0.038 & 0.120 & 0.190 \\
& \textbf{Ours} & \textbf{0.929} & \textbf{0.665}
  & \textbf{0.751} & \textbf{0.962} & \textbf{0.810}
  & \textbf{0.715} \\
\midrule
\multirow{4}{*}{\rotatebox[origin=c]{90}{\textit{VLM}}}
& TripoSG & 0.000 & 0.020 & 0.056 & 0.000 & 0.021 & 0.029 \\
& ViPS & 0.070 & 0.085 & 0.173 & 0.100 & 0.108 & 0.169 \\
& NeuROK & 0.070 & 0.134 & 0.077 & 0.000 & 0.071 & 0.175 \\
& \textbf{Ours} & \textbf{0.860} & \textbf{0.761}
  & \textbf{0.693} & \textbf{0.900} & \textbf{0.801}
  & \textbf{0.627} \\
\bottomrule
\end{tabular}

\end{table}

We evaluate semantic alignment quantitatively in Table~\ref{tab:alignment} through a user study with responses from both human participants and a VLM.
The study consists of $20$ forced-choice comparisons split evenly across two questions designed to evaluate both transfer \emph{quality}, i.e., semantic similarity of the transferred deformation, and \emph{plausibility} of the deformation. %
The comparisons are sampled randomly from our test set of $80$ transfer tuples.
We perform the study both with $23$ human participants and with the VLM Claude Opus 5.5~\cite{Anthropic2026ClaudeOpus}.
We report the Luce Spectral Ranking score~\cite{maystre2015fast} for each method (higher is better).
On both criteria, our method achieves higher human and VLM scores than baselines. We also find that human and VLM scores have strong agreement, 88\% on transfer and 74\% on plausibility.

The supplement additionally provides quantitative evaluation of ground-truth deformation transfers on quadrupeds, a subset of shapes where we can obtain ground truth with the SMAL model~\cite{zuffi20173d}.

\subsection{Interpretability}
\label{subsec:interpretability}
To explore shape deformations, a deformation space needs to be easy to navigate in addition to being aligned between shapes. We measure three properties that are important for easy navigation: (a)~\emph{density}, i.e., plausible deformations should be dense in the space so that a traversal encounters few implausible deformations, (b)~\emph{smoothness}, i.e., moving in the deformation space should give smooth deformation changes and avoid sudden jumps, and (c)~\emph{compositionality}, i.e.,  latent space arithmetic should work as expected. Results for all three are shown in Table~\ref{tab:interpretability}. Below we discuss each.

\begin{figure}
    \centering
    \vspace{2mm}
    \includegraphics[width=\linewidth]{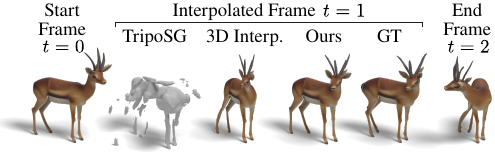}
    \vspace{-5mm}
    \caption{\textbf{Latent Space Interpolation.} \ourmethod learns a smooth latent space organized such that plausible atomic motions largely correspond to straight latent trajectories. This allows for meaningful interpolation in latent space. Given a ground truth sequence where the gazelle turns its head, interpolating in TripoSG latent space results in noise since the space is sparse. Directly interpolating the 3D vertex coordinates (``3D Interp.'') results in distorted shapes like the squashed head. Interpolating in our latent space gives the plausible motion of the gazelle turning its head.
    }
    \label{fig:keyframe}
\end{figure}

\smallskip
\noindent
\textbf{Density.}
To measure density, 
we sample random coordinates in the deformation spaces of each method using a random direction and magnitude, where magnitudes correspond to the mean vertex displacement of the resulting deformation for fair comparison. 
We use the shape $p$ from our $60$ test set tuples $(p, p')$ as base shape and sample magnitudes up to twice the mean vertex displacement of $p'$.
We compare the VLM-perceived plausibility of the resulting deformations,
and find that global latent spaces like TripoSG~\cite{li2025triposg} are sparse given their high dimensionality, producing many implausible results. Local spaces such as ViPS or NeuROK perform more competitively, but our method consistently produces the most plausible deformations. \cref{fig:demo} (right) gives a small visual comparison to TripoSG.

\smallskip
\noindent
\textbf{Smoothness.}
We evaluate the smoothness of a space by placing 17 samples evenly along the chord between the base and deformed shapes $(p, p')$ in each of our $60$ test set tuples and geometrically measuring the differences between adjacent samples. We measure both the ratio between the max and mean surface distance (Jump) and the mean second difference (Jitter).
On both metrics, our approach reports smoother results than all baselines.
This smoothness is visually demonstrated in \cref{fig:keyframe}, where we interpolate between a start frame (left) and end frame (right), with different methods (middle). Our approach produces smoother and more plausible latent space interpolations than baseline methods. Interpolations in global shape space (TripoSG~\cite{li2025triposg}) decode to implausible shapes since the space is not dense. Direct 3D interpolation has no semantic awareness, producing unrealistic proportions such as the narrow head. Interpolating in our latent space smoothly bridges the start and end keyframes, giving a data-informed (and thus plausible) intermediate state.

\begin{table}[t]
\centering
\small
\setlength{\tabcolsep}{3.5pt}
\caption{\textbf{Interpretability Evaluation.} We evaluate the density, smoothness, and latent arithmetic capabilities of several edit space representations. Our method achieves the best density and smoothness and is the only approach that supports both compositions and scaling for latent arithmetic.}
\label{tab:interpretability}
\begin{tabular}{l c cc cc}
\toprule
 & Density & \multicolumn{2}{c}{Smoothness} & \multicolumn{2}{c}{Latent Arith.} \\
\cmidrule(lr){2-2} \cmidrule(lr){3-4} \cmidrule(lr){5-6}
Method & Plaus. $\uparrow$ & Jump $\downarrow$ & Jitter $\downarrow$ & Comp. $\downarrow$ & Scale $\uparrow$ \\
\midrule
TripoSG & 0.02 & 4.73 & -- & \textbf{2.69} & 0.04 \\
ViPS    & 0.37 & 2.90 & 0.72 & 10.58 & 0.11 \\
NeuROK  & 0.21 & 1.92 & 0.34 & 4.82 & 0.11 \\
\textbf{Ours}    & \textbf{0.40} & \textbf{1.12} & \textbf{0.10} & \textbf{2.69} & \textbf{0.74} \\
\bottomrule
\end{tabular}
\end{table}

\smallskip
\noindent
\textbf{Latent Arithmetic.}
\ourmethod{} supports latent space arithmetic near the origin for many deformations. In \cref{fig:composition}, we show that we can amplify a motion such as raising the head by simply scaling the latent deformation code. Additionally, we can add two distinct deformations in latent space (raise head and extend legs) and decode this new coordinate to obtain a deformation that combines the semantics of the two individual codes. Furthermore, adding the same latent offset to two different latent coordinates that decode to different variations of the shape will produce a semantically similar edit, even if the actual geometric deformations differ slightly between examples. For example, moving along the head height axis has the same semantic effect regardless of where you start on the leg stride axis.

To compare the latent arithmetic capabilities across methods, we measure each method's ability to scale and composite deformations in latent space. For scale, we encode the $60$ source deformations from our user study and scale the corresponding latent coordinates. We then ask a VLM to compare methods head-to-head on how well the resulting decoded latent matches the prescribed scale. For composition, we sample $2$ plausible deformations on $60$ base shapes split evenly across SMAL, SOMA~\cite{soma2026}, and PartNetMobility and composite the two deformations for each shape in latent space. Since these are parametric shape representations, we composite the parameters to construct ground truth compositions of these deformations and measure Chamfer distance between our decoded latent compositions and this ground truth (see \cref{tab:interpretability}, ``Latent Arith.''). Our method is the only approach to support both compositions and scaling.

\subsection{Accuracy}
\label{subsec:recon}
Irrespective of properties like alignment or interpretability, deformation spaces are only useful if they can faithfully represent the desired deformation. We compare our method and baselines in their ability to reconstruct deformations,
reporting the Chamfer distance between the ground truth and reconstructed deformed 3D shapes $p'$ (see \cref{tab:reconstruction}). Our method demonstrates competitive reconstruction accuracy to baseline approaches on all categories.

\begin{table}[t]
\centering
\small
\caption{\textbf{Reconstruction Accuracy.} We report reconstruction error as mean L1 Chamfer distance (CD) across $60$ deformations ($20$ each from ViPS, PartNetMobility, and Objaverse). Best results are in \textbf{bold}, second-best \underline{underlined}. We achieve competitive reconstruction on each category and report the best accuracy overall. }
\label{tab:reconstruction}
\begin{tabular}{lcccc}
\toprule
& \multicolumn{4}{c}{CD $\times 10^{2}$ $\downarrow$} \\
\cmidrule(lr){2-5}
Method & \texttt{ViPS} & \texttt{PartNM} & \texttt{ObjA} & All \\
\midrule
ViPS & \textbf{1.49} & 7.16 & \textbf{2.49} & \underline{3.71} \\
NeuROK & 3.60 & \textbf{3.41} & 4.56 & 3.86 \\
\textbf{\ourmethod{} (Ours)} & \underline{1.89} & \underline{5.10} & \underline{3.33} & \textbf{3.44} \\
\bottomrule
\end{tabular}
\end{table}

\subsection{Ablations}
\label{subsec:ablations}

We evaluate key design choices by ablating our ViPS-trained model on the test sets \texttt{ViPS} and \texttt{ObjA}. \texttt{Cross} is also included for the alignment evaluation. Results are shown in \cref{tab:ablations} and the supplement includes additional ablations.

\noindent
\textbf{Importance of Deformation Space Representation.}
A key goal of our method is to decouple deformations from the shapes they are applied to.
We introduce two design choices that facilitate this: (i) using relative latent coordinates $w_{\deform{p}{p'}}$ instead of absolute coordinates $g_{\deform{p}{p'}}$ and (ii) a decoder $\psi(x, w\ |\ z_p)$ conditioned on the base shape $z_p$.
To ablate (i), we train a variant in which we use absolute coordinates $g_{\deform{p}{p'}}$ as encoder outputs (Abs. Coords.)
and find that this reduces alignment and interpretability. Intuitively, using relative coordinates increases alignment as small deformations give small latents by construction. To ablate (ii), we train a variant where our decoder is only conditioned on the MeshFM component $z_p^\text{M}$ of the base shape, but not the TripoSG component $z_p^\text{T}$ (w/o TripoSG Cond.), also resulting in decreased alignment and interpretability, 
with an additional degradation of reconstruction accuracy. 
Intuitively, when removing the TripoSG component, 
the latent space is forced to encode information about the base shape, rather than just the deformation.

\begin{table}[t]
\centering
\small
\setlength{\tabcolsep}{3pt}
\caption{\textbf{Ablations.} We ablate three key design choices: using relative latent coordinates (Abs. Coords.), conditioning the decoder on TripoSG features (w/o TripoSG Cond.), and using MeshFM features in addition to TripoSG (w/o MeshFM). We can see that all three choices are necessary for an explorable deformation space.}
\label{tab:ablations}
\begin{tabular}{l cc cc c}
\toprule
 & \multicolumn{2}{c}{Align. (LSR $\uparrow$)} & \multicolumn{2}{c}{Interp.} & Recon. \\
\cmidrule(lr){2-3} \cmidrule(lr){4-5} \cmidrule(lr){6-6}
Variant & Cross & All & Jitter $\downarrow$ & Comp. $\downarrow$ & CD $\downarrow$ \\
\midrule
Abs. Coords.        & 0.15 & 0.20 & 0.17 & 2.53 & 2.75 \\
w/o TripoSG Cond.     & 0.18 & 0.30 & 0.11 & 1.40 & 2.81 \\
w/o MeshFM          & 0.05 & 0.09 & 0.10 & 1.44 & 3.16 \\
\textbf{Full model} & \textbf{0.62} & \textbf{0.41} & \textbf{0.09} & \textbf{1.00} & \textbf{2.61} \\
\bottomrule
\end{tabular}
\end{table}

\smallskip
\noindent
\textbf{Importance of MeshFM Features.}
We add MeshFM features to provide local semantic features that can distinguish between different shape parts. Intuitively, recognizing semantically similar shape parts is important for good alignment. To validate this intuition, we train a variant with only TripoSG features in the base shape space (w/o MeshFM). As expected, this leads to reduced alignment and we can also see reduced reconstruction accuracy, possibly because the features provide an added information channel.

\section{Conclusion}
\label{sec:conclusion}

We introduced \ourmethod{} to learn aligned deformation spaces whose coordinates carry similar meaning across shapes, within and across categories.
The key is to encode the deformation rather than the deformed shape; semantic alignment then emerges without correspondences, rigs, or semantic labels.
More broadly, relative encodings may be a simple route to shared structure across diverse 3D assets.

\smallskip
\noindent\textbf{Limitations and future work.} 
Our spaces are aligned, but come unlabeled: users have to find directions by example, via text-driven sliders, or by exploration.
Since directions are shared across shapes, we can find complementary directions and name them only once, \eg, by a VLM observing their effect on a few shapes, yielding a searchable vocabulary of deformations.
Further, our deformation fields do not enforce the piecewise rigidity of articulated objects. Modeling articulation explicitly, \eg, by jointly segmenting and assigning  part-wise rigid motions, can help improve accuracy on articulated shapes while keeping the space aligned.

\medskip
\noindent\textbf{Acknowledgments.} We thank the members of Adobe Research and 3DL for their insightful feedback and suggestions. This work was supported by Adobe Research as well as by NSF grants 2140001, 2304481, 2335493, 2402894, 2542757, BSF grant 2022363, the UCL AI Centre, the Bennett Family AI + Science Collaborative Research Program, and gifts from Adobe, Snap, and Google. Honglin Chen is supported by the Roblox Graduate Fellowship. We are grateful for the computing resources, services, and staff expertise of both Adobe Research and the University of Chicago.

{
    \small
    \bibliographystyle{ieeenat_fullname}
    \bibliography{main}
}

\clearpage
\setcounter{page}{1}
\maketitlesupplementary

\section{Overview}

This document provides more detailed information about several aspects of our method, starting from applications in \cref{sec:applications}, additional alignment evaluation and additional ablations in \cref{sec:supp_alignment} and~\ref{sec:supp_ablations}, additional method details in \cref{sec:supp_method_details}, details related to dataset construction and differences between non-rigid and part-wise rigid deformations in \cref{sec:supp_dataset_details}, and additional details about the evaluation setup in \cref{sec:supp_eval_setup_details}.

\section{Applications}
\label{sec:applications}

The properties exhibited by our edit space enable many downstream applications spanning shape exploration, text-guided deformation, and drag-based editing, all interactively.

\smallskip
\noindent
\textbf{Exploration of Shape Variants.}
In \cref{fig:demo}, we show that random walks through our latent space result in plausible deformation sequences of a shape. Thus, \ourmethod{}'s latent space can be used to quickly generate and explore plausible shape variants.

\begin{figure*}
    \centering
    \includegraphics[width=\linewidth]{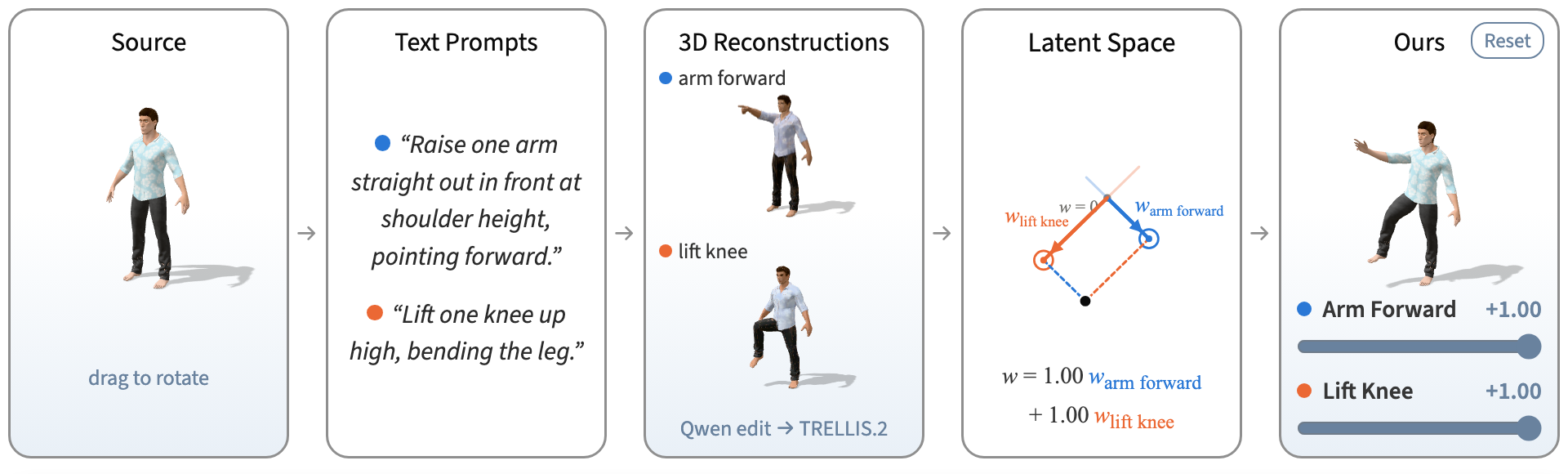}
    \caption{\textbf{Text-Guided Deformation.} We show \ourmethod{} can be used to perform text-guided deformations of shapes. We first render an image of the source shape and use a text-driven image editing model to edit the render according to the desired text prompt. We then reconstruct a 3D shape from this edited image and encode it into our latent space. From this, we produce an edit slider for the text prompt by decoding along the line connecting the encoded coordinate and the origin. Since our space supports latent arithmetic, we can combine these sliders to obtain meaningful and interpretable edit combinations.}
    \label{fig:applications-text}
\end{figure*}

\smallskip
\noindent
\textbf{Text-Guided Deformation Sliders.}
\ourmethod{} can be used to smoothly deform a shape with one or multiple continuous sliders, each corresponding to a text prompt (see \cref{fig:applications-text}).
To identify a text-guided deformation slider, we first render our base shape and use a text-guided image editor to edit this render to reflect the instructions provided by the user. From this edited image, we reconstruct a new 3D shape using an off-the-shelf image-to-3D model (TRELLIS.2~\cite{xiang2026native}, SAM3D~\cite{chen2026sam}, TripoSG~\cite{li2025triposg}). Encoding this new shape with our model gives a target latent coordinate that we use to define a slider axis from the origin to the target coordinate. Combining multiple such slider axes spans a subspace of our deformation space that is well-behaved due to the interpretability and compositionality of our deformation space.
As shown in \cref{fig:applications-text}, this allows
users to interactively and intuitively edit the shape with multiple text-guided sliders at once.

\begin{figure}
    \centering
    \includegraphics[width=\linewidth]{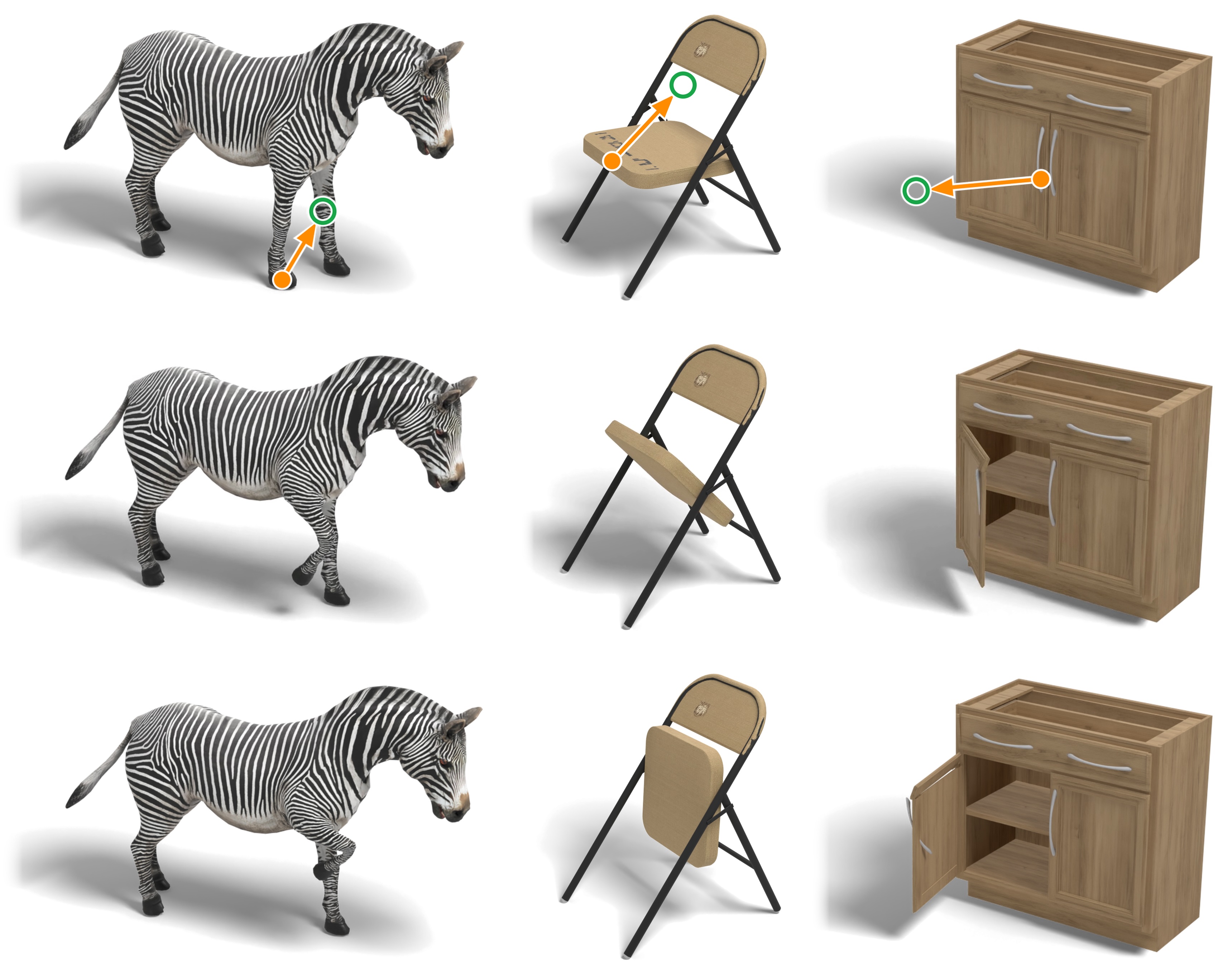}
    \caption{\textbf{Drag-Based Deformation.} We show our \ourmethod{} can be used to perform drag-based deformations of shapes. We drag a point on the shape (orange dot) and optimize the shape's latent code through our decoder so that the point follows the drag to its target (green circle). Since the result stays within the learned deformation space, the rest of the shape moves plausibly with it.}
    \label{fig:applications-drag}
\end{figure}

\smallskip
\noindent
\textbf{Drag-Based Deformation.}
Our deformation space also supports drag-based editing (see \cref{fig:applications-drag}). Given handle points
$\{h_i\}$, each the mean of a small vertex patch, that the user drags to target positions $\{t_i\}$, we optimize the
deformation code directly:
\begin{align}
  w^* = \argmin_{w} \sum_i \big\| h_i + \hat{D}_{w}(h_i) - t_i \big\|^2 + \lambda \|w\|^2,
\end{align}
where $\hat{D}_{w}(h_i)$ is the displacement of handle $h_i$ under the deformation obtained by decoding $w$ with
$\psi$ (and, for NJF fields, solving \cref{eq:solve}). The second term is proportional to the negative log-likelihood under the standard normal prior that our KL regularization encourages, and favors likely codes.

Classical handle-based methods such as ARAP~\cite{sorkine2007rigid} or biharmonic deformation~\cite{jacobson2011bounded} minimize a purely geometric energy and have no knowledge of plausible deformations. In contrast, our method finds the deformation that best satisfies the handle constraints within our plausible deformation space, leading to natural-looking deformations.

\begin{table}[t]
\centering
\setlength{\tabcolsep}{3pt}
\caption{\textbf{Extended VLM Alignment Eval.} We compare our deformation transfer \emph{quality} and \emph{plausibility} to baselines using the Luce Spectral Ranking (LSR) score for VLM responses to $80$ user study forced-choice comparisons split over $4$ data categories. We now include two additional baselines: ARAP and AnimateAnyMesh. Our method still achieves the highest human and VLM preference rates, demonstrating superior semantic alignment across shapes.}
\small
\label{tab:supp_alignment}
\begin{tabular}{@{}l ccccc c@{}}
\toprule
& \multicolumn{5}{c}{Transfer Quality $\uparrow$}
  & Plaus. $\uparrow$ \\
\cmidrule(lr){2-6} \cmidrule(lr){7-7}
Method & \texttt{ViPS} & \texttt{PartNM} & \texttt{ObjA}
  & \texttt{Cross} & All & All \\
\midrule
TripoSG        & 0.000 & 0.013 & 0.033 & 0.000 & 0.013 & 0.018 \\
ViPS           & 0.044 & 0.054 & 0.102 & 0.075 & 0.071 & 0.109 \\
NeuROK         & 0.044 & 0.086 & 0.045 & 0.000 & 0.046 & 0.113 \\
AnimateAnyMesh & 0.000 & 0.122 & 0.058 & 0.055 & 0.058 & 0.173 \\
ARAP           & 0.365 & 0.235 & 0.351 & 0.196 & 0.286 & 0.183 \\
\textbf{Ours}  & \textbf{0.547} & \textbf{0.489}
  & \textbf{0.409} & \textbf{0.675} & \textbf{0.525}
  & \textbf{0.403} \\
\bottomrule
\end{tabular}
\end{table}

\section{Additional Alignment Evaluation}
\label{sec:supp_alignment}
We provide an extended VLM-based evaluation of deformation space alignment in Table~\ref{tab:supp_alignment}. We add two baselines that perform deformation transfer: As-Rigid-As-Possible (ARAP)~\cite{sorkine2007rigid} and AnimateAnyMesh~\cite{wu2025animateanymesh}. ARAP is a classical approach that parameterizes a deformation with a set of surface point drags and optimizes to fulfill these drags while keeping the shape deformation as rigid as possible. To transfer a source deformation $\deform{p}{p'}$ to a target $q$, we place $K=21$ handles on $q$ by farthest-point sampling and match each handle to the source vertex with the most similar Diff3F feature~\cite{Dutt_2024_CVPR}. We then drag each handle by the corresponding displacement of its matched source vertex in $p'$ (scaled by the ratio of the two shapes' bounding-box diagonals) and use ARAP to solve for the full deformation $q'$. AnimateAnyMesh is a state-of-the-art method to animate a 3D shape using a text prompt. We describe our source deformation $\deform{p}{p'}$ with a text prompt generated by a VLM (Qwen3.8-27B~\cite{qwen3827b}): given renders of $p$, $p'$, and the target $q$, it writes one sentence stating which parts of $q$ should move, in which direction, and roughly how far (e.g., ``The dog is raising its front left leg and lowering its head.''), matching the style of AnimateAnyMesh's training captions. We then animate $q$ with this prompt and pick $q'$ as the animation frame with the largest mean vertex displacement from the first frame. Since the transfer is based purely on text, it is often inaccurate. ARAP performs surprisingly well, but since it is purely geometric, it still falls behind our approach.

In addition to these perceptual studies, in Table~\ref{tab:supp-smal-transfer}, we run a fully geometric transfer evaluation with ground truth deformations $q'$. To obtain ground truth deformations, we focus on quadrupeds only and use SMAL~\cite{zuffi20173d} for ground truth deformation transfer, 
which models deformations for $5$ diverse families of quadrupeds (cats, dogs, horses, cows, and hippos) using a single shared parameterization. For this evaluation, we randomly sample $10$ SMAL poses and apply them to $15$ randomly sampled shapes ($3$ from each of the $5$ families). We then form $180$ cross-category pairs and $30$  same-category pairs. For each source/target pair, we deform both shapes from rest to each of the $10$ sampled poses for a total of $2100$ paired transfers. To evaluate transfer accuracy, we use each method to transfer the deformation from the source shape to the target shape and measure the Chamfer distance between the transferred result and the ground truth target deformation (see \cref{tab:supp-smal-transfer}). Our method produces the lowest geometric error, matching the results observed on the other transfer evaluations and indicating better latent space alignment and transfer capabilities for our method.

\begin{table}[t]
\centering
\small
\caption{\textbf{SMAL Pose Transfer.} We use the SMAL parametric model for quadrupeds to compute ground truth transfers of pose from a source animal to a target animal of the same category (Same Category, 300 transfers) or different category (Cross Category, 1800 transfers). We then perform these same transfers with our method and baseline approaches, reporting the L1 Chamfer distance $\times 10^2$ between each method's result and the ground truth.}
\label{tab:supp-smal-transfer}
\begin{tabular}{lccc}
\toprule
Method & Same Category $\downarrow$ & Cross Category $\downarrow$ & All $\downarrow$ \\
\midrule
TripoSG & 2.33 & 3.53 & 3.36 \\
ViPS    & 3.42 & 4.57 & 4.41 \\
NeuROK  & 2.72 & 3.16 & 3.09 \\
\textbf{Ours}    & \textbf{1.00} & \textbf{1.22} & \textbf{1.19} \\
\bottomrule
\end{tabular}
\end{table}

\begin{table}[t]
\centering
\small
\setlength{\tabcolsep}{3pt}
\caption{\textbf{Additional Ablations.} We provide additional ablations to \cref{tab:ablations} comparing our method to an approach where the decoder is only conditioned on the latent code $w$ and the positionally encoded 3D points $x$ (no TripoSG or MeshFM feature inputs to the decoder). We ablate five key design choices and see that all five choices are necessary for an explorable deformation space.}
\label{tab:supp-ablations}
\begin{tabular}{l cc cc c}
\toprule
 & \multicolumn{2}{c}{Align. (LSR $\uparrow$)} & \multicolumn{2}{c}{Interp.} & Recon. \\
\cmidrule(lr){2-3} \cmidrule(lr){4-5} \cmidrule(lr){6-6}
Variant & Cross & All & Jitter $\downarrow$ & Comp. $\downarrow$ & CD $\downarrow$ \\
\midrule
Abs. Coords.          & 0.11 & 0.14 & 0.17 & 2.53 & 2.75 \\
w/o TripoSG Cond.     & 0.13 & 0.22 & 0.11 & 1.40 & 2.81 \\
w/o MeshFM            & 0.04 & 0.06 & 0.10 & 1.44 & 3.16 \\
w/o Shape Cond.       & 0.24 & 0.20 & 0.13 & 1.17 & 2.88 \\
Fixed Base            & 0.04 & 0.07 & \textbf{0.08} & 2.07 & 3.52 \\
\midrule
\textbf{Full model}   & \textbf{0.45} & \textbf{0.30} & 0.09 & \textbf{1.00} & \textbf{2.61} \\
\bottomrule
\end{tabular}
\end{table}

\section{Additional Ablations}
\label{sec:supp_ablations}
In addition to Table~\ref{tab:ablations}, we ablate two more design decisions and provide extended results in Table~\ref{tab:supp-ablations}.

\smallskip
\noindent
\textbf{Importance of Shape-Conditioning the Decoder.}
In addition to showing the importance of providing TripoSG features to the decoder, we also show the importance of providing any kind of base shape information to the decoder. We train a variant of our model without condition $z_p$ in the decoder $\psi(x, w\ |\ z_p)$ (w/o Shape Cond.) and find that, similar to removing TripoSG features only, this reduces alignment and interpretability significantly. Intuitively, removing the base shape conditioning from the decoder forces it to store information about the base shape in the deformation space, effectively entangling it with the base shape.

\smallskip
\noindent
\textbf{Importance of Random Base Frames.}
Our training data consists of animation sequences. A natural choice to obtain deformations $(p, p')$ is to pick the first frame for $p$ and a random frame for $p'$. We instead use random frames for both $p$ and $p'$.
Our hypothesis is that this allows the model to see deformations relative to a more diverse set of base shapes, thus enabling better generalization. Our ablation supports this hypothesis as evidenced by the lower reconstruction accuracy when always using the first frame (Fixed Base).

\section{Additional Method Details}
\label{sec:supp_method_details}

\subsection{Base Shape Space}
As described in the main paper, we reduce the dimensionality of MeshFM features $z_p^\text{M}$ with a PCA projection. The original MeshFM features for any query point have $1536$ dimensions and we use PCA to select the $64$ highest-variance eigenvectors. The PCA transform is pre-computed over $64$ random shapes from the training set, with $2048$ surface points sampled on each.

\subsection{Deformation Space Decoder}
To convert TripoSG token sequences $z_{p,j}^\text{T}$ into a field that is queryable at any 3D point $x$, we train a small transformer $\nu(x | \{z^\text{T}_{p,j}\})$ with cross-attention from $x$ to $\{z^\text{T}_{p,j}\}$. We use a sinusoidal encoding for the query point $x$, project both the query embedding and the token embeddings to $256$ dimensions with linear layers, use two cross-attention + feed-forward blocks with 8 attention heads, followed by a linear projection back to $64$ dimensions. This transformer is trained as part of the decoder.

\subsection{Displacement Field}
To obtain per-vertex displacements $D_{\deform{p}{p'}}$ for a mesh with vertices $v \in V$ from a deformation field modeled by $\psi$, we use the following approaches, depending on the type of deformation field:

\smallskip
\noindent
\textbf{\displacefield.}
Since $\psi$ is a displacement field, we can simply query $\psi$ at each vertex $v \in V$.

\smallskip
\noindent
\textbf{Neural Jacobian Field.}
We query $\psi$ at the centroid of each face $f \in F$ to obtain per-face Jacobians $J_{f,\deform{p}{p'}}$.
Then, following NJF~\cite{aigerman2022neural}, we
solve the following Poisson equation using the per-face Jacobians as targets with a least-squares optimization:
\begin{align}
    D_{\deform{p}{p'}} = \argmin_{\tilde{D}} \sum_{f \in F} a_f \left\| \nabla_f \tilde{D}_{\deform{p}{p'}} - J_{f,\deform{p}{p'}} \right\|^2
    \label{eq:solve}
\end{align}
where $a_f$ and $\nabla_f$ are the area and gradient operator of face $f$, respectively, and $\nabla_f\mathcal{D}$ gives the Jacobian of the deformation on face $f$ that is induced by $\mathcal{D}$.
At training time, our reconstruction loss is applied to $D_{\deform{p}{p'}}$; to propagate its gradients through the optimization in \cref{eq:solve}, we use a differentiable Poisson solver~\cite{nicolet2021large}.

\section{Dataset Construction Details}
\label{sec:supp_dataset_details}
For training, we obtain deformations $(p,p')$ by sampling random frame pairs from the animation sequences in a given dataset. We train on subsets of ViPS~\cite{chen2026vips} and PartNetMobility~\cite{xiang2020sapien} and evaluate on different subsets of ViPS and PartNetMobility, as well as on a subset from Objaverse~\cite{deitke2023objaverse}. Our data includes both non-rigid deformations (ViPS~\cite{chen2026vips} and a subset of Objaverse~\cite{deitke2023objaverse}) and part-wise rigid deformations (PartNetMobility~\cite{xiang2020sapien} and a subset of Objaverse). Since these two types of deformations are quite distinct, there are some differences in how we process them:

\smallskip
\noindent
\textbf{Non-rigid deformations.}
We use Neural Jacobian Fields as deformation fields.
We mean-center both the ground truth deformations $D_{\deform{p}{p'}}^\text{gt}$ and the predicted deformations $D_{\deform{p}{p'}}$
to remove global rigid translations, such as the global forward translation of a walking character.

\smallskip
\noindent
\textbf{Part-wise rigid deformations.}
We use \displacefield{}s as deformation fields.
We do not mean-center deformations as part-wise deformations typically have a base part that should remain static (such as the body of a drawer cabinet). However, as each shape part should only perform rigid transformations, we fit per-part rigid transformations to $D_{\deform{p}{p'}}$ as a post-process at inference time. For this purpose, we assume that a segmentation of the input 3D shape into parts is given. This can be an over-segmentation, as long as parts with different rigid deformations are in different segments. Both our Objaverse subset and PartNetMobility provide such an over-segmentation, and typically artist-generated meshes of human-made objects with part-wise rigid animations will come with such an over-segmentation. If an input object does not provide this segmentation, using existing 3D segmentation methods such as PartField~\cite{partfield2025} or HoloPart~\cite{yang2025holopart} would be an option.

\section{Evaluation Setup Details}
\label{sec:supp_eval_setup_details}
Here we provide additional details about the VLM used for test set selection, the user study, and the VLM that we used as an additional participant in the user study to evaluate deformation space alignment.

\smallskip
\noindent
\textbf{VLM-based test set selection.}
We use Claude Opus 5.5~\cite{Anthropic2026ClaudeOpus} as the VLM to select tuples $(p,p',q)$ of deformations $\deform{p}{p'}$ and target base shapes $q$ that we use as test set to evaluate deformation transfer. The VLM is asked to select tuples that do not have artifacts and where the rest shapes $p$ and $q$ are reasonably well aligned so that it is not ambiguous what $q'$ should look like given $(p,p',q)$.

\begin{figure*}[t]
    \centering
    \includegraphics[width=\linewidth]{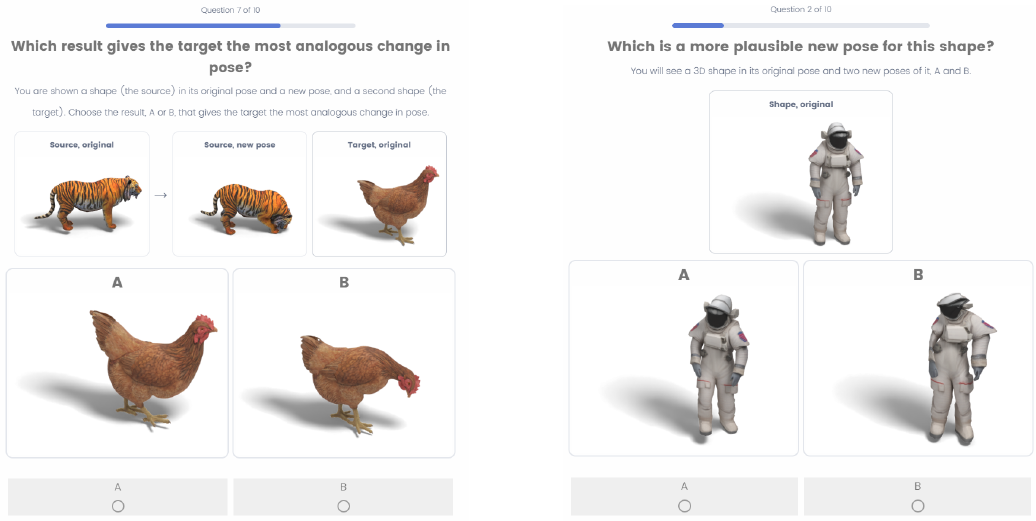}
    \caption{\textbf{User Study Screenshots.} Left: The first part of the study that evaluates deformation transfer. Right: The second part of the study that evaluates the plausibility of deformations.}
    \label{fig:user_study}
\end{figure*}

\smallskip
\noindent
\textbf{Additional user study details.}
We show two screenshots of our user study in Figure~\ref{fig:user_study}, one for each of the two parts of the study (alignment and plausibility).

\smallskip
\noindent
\textbf{VLM-based alignment evaluation.}
We also use Claude Opus 5.5 as an additional participant in our user study. We include the same renders shown to users and the following prompts for transfer:
\begin{lstlisting}[basicstyle=\footnotesize\ttfamily, frame=tb, backgroundcolor = \color{Apricot}]
You are shown a shape (the source) in its
original pose and a new pose, and a second shape
(the target). Choose the result, A or B, that
gives the target the most analogous change in
pose.

Source, original:
[image]
Source, new pose:
[image]
Target, original:
[image]
Which result gives the target the most analogous
change in pose?

A
[image]
B
[image]
Answer with A or B.
\end{lstlisting}
and plausibility:
\begin{lstlisting}[basicstyle=\footnotesize\ttfamily, frame=tb, backgroundcolor = \color{Apricot}]
You will see a 3D shape in its original pose and
two new poses of it, A and B. A result that looks
the same, or almost the same, as the original
pose is not a new pose.

Shape, original:
[image]
Which is a more plausible new pose for this
shape?

A
[image]
B
[image]
Answer with A or B.
\end{lstlisting}

\end{document}